\documentclass{article}
\usepackage{spconf,amsmath,amssymb,amsfonts,graphicx}
\usepackage{booktabs}
\usepackage{array}
\usepackage{xcolor}
\usepackage{flushend}
\usepackage[hidelinks]{hyperref}

\begin{document}
\ninept

\title{IS MULTIMODAL ROBUSTNESS REALLY MULTIMODAL? AUDITING AND MATCHING MODALITY UTILITY UNDER TEXT DEGRADATION}

\name{Tianqi Xia$^{1}$\sthanks{Corresponding author: T. Xia (email: tqxia@cug.edu.cn).}  \qquad Luyan Zhang$^{2}$}

\address{%
  \begin{tabular}{@{}c@{\hspace{1in}}c@{}}
    $^{1}$ China University of Geosciences, Wuhan, China & $^{2}$ Northeastern University, USA
  \end{tabular}%
}

\maketitle

\begin{figure*}[!t]
    \centering
    \includegraphics[width=\textwidth]{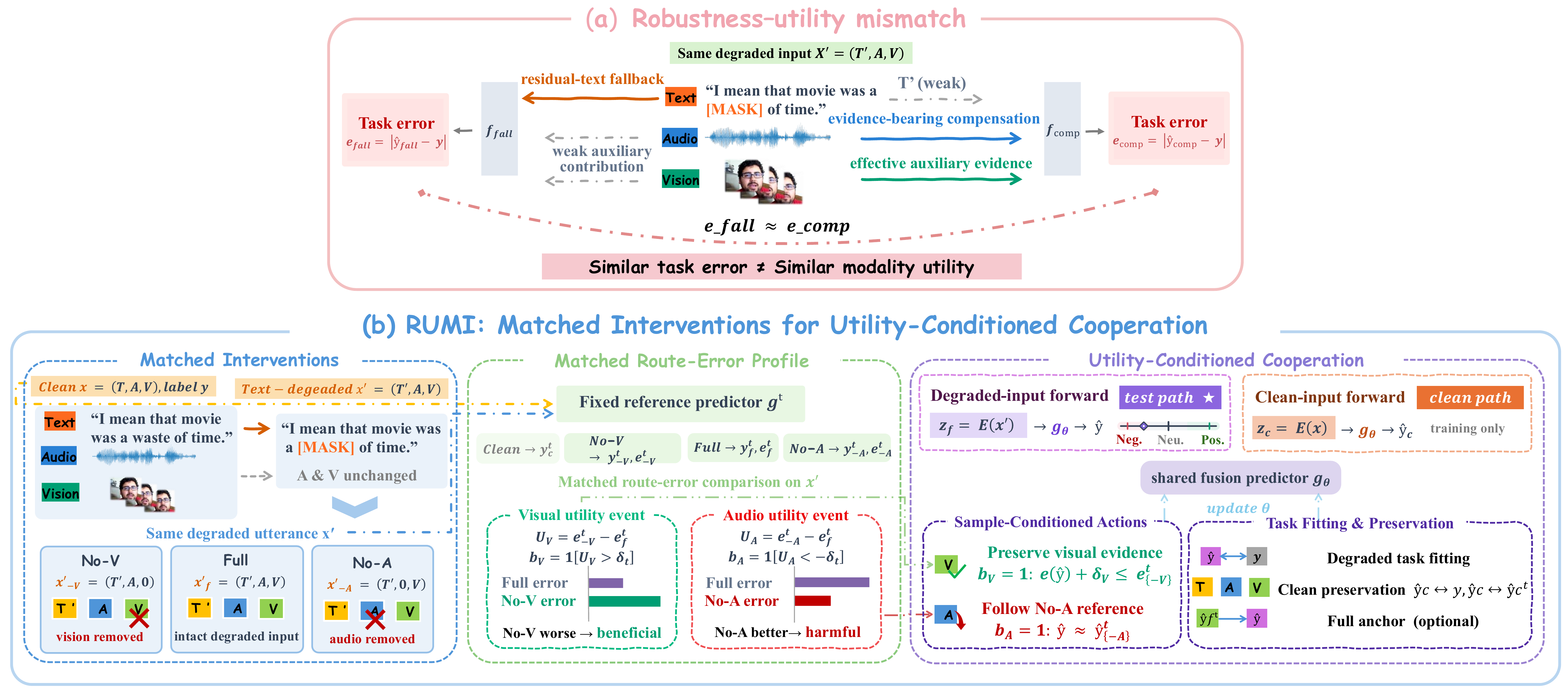}
    \caption{Overview of RUMI. (a) Similar errors can conceal different modality
    utility. (b) Matched reference errors provide visual-preservation and
    audio-restraint supervision for DCAF's native fusion predictor.
    Reference routes are used for training; inference retains one
    full-input path.}
    \label{fig:rumi-overview}
\end{figure*}

\begin{abstract}
Robust multimodal learning is commonly assessed by task performance under
input degradation, yet similar errors can conceal different modality-use
patterns. We identify this robustness--utility mismatch in multimodal
sentiment analysis and introduce
\textbf{R}obustness--\textbf{U}tility \textbf{M}atching via
\textbf{I}nterventions (\textbf{RUMI}). RUMI derives sample-wise supervision
from the error differences between full, no-vision, and no-audio predictions
of a fixed reference on the same degraded utterance. Visual-preservation and
audio-restraint objectives, together with clean-path supervision, guide the
backbone's native fusion predictor.
On CMU--MOSI and CMU--MOSEI, RUMI improves degradation-adapted DCAF,
with the largest gains under severe masking. Under matched training
on three ASR transcript sources, RUMI outperforms both no-utility and
randomized-selection controls. We also implement route-derived supervision
on MMIM. Reference routes are discarded after training, retaining the
original single-pass inference graph.
Code: \url{https://github.com/tqxia77/RUMI}.
\end{abstract}


\section{Introduction}

Robust multimodal learning seeks reliable predictions when input evidence is
degraded. In multimodal sentiment analysis (MSA), text often provides the
strongest signal~\cite{hazarika2022analyzing}, while acoustic delivery and
visual behavior offer complementary evidence~\cite{zadeh2017tensor}. When text
is corrupted, audio-visual cues can compensate for lost lexical content. Yet
similar task errors can also arise when predictions remain dominated by
surviving text. Task performance alone does not distinguish these patterns of
modality use~\cite{parcalabescu2023mmshap}. We call this discrepancy the
robustness--utility mismatch.

Prior robust MSA methods improve degraded-input representations through
cross-modal translation, imagination, and noise-resistant learning~\cite{pham2019mctn,zhao2021mmin,zhang2024lnln}.
Hierarchical representations and teacher--student transfer further strengthen
incomplete-input learning~\cite{li2024hrlf,li2024corrkd}.
Self-distillation and modality imagination also support prediction when
text is unavailable~\cite{weng2025missing}. Robustness objectives, prompting,
and affective recovery address other forms of missing or corrupted
evidence~\cite{lin2023missmodal,guo2024prompt,huang2026recap}.

A complementary line examines how modalities participate in prediction.
Multimodal optimization can under-use weaker streams even when fusion improves
task performance~\cite{peng2022ogm}. Contribution-aware objectives adapt
cooperation using sample- or learner-level estimates~\cite{mai2024boosting,wei2024valuation}.
Counterfactual and debiasing methods address uneven modality
dependence~\cite{sun2022counterfactual,sun2023debiasing}, while uncertainty-aware
methods model unreliable or incomplete evidence~\cite{chen2026ucmib,zhu2025prmf}.
Dynamic reliability estimates guide cross-modal repair and
fusion~\cite{ddsrnet2026}, and instance-level diagnostics reveal harmful
modality participation~\cite{zhang2025sabotage}.
For training under degradation, the signed effect of modality removal offers
a direct task-error signal for selecting preservation and restraint targets.

An intact auxiliary stream can help one utterance yet increase error on
another, motivating supervision that depends on its sample-wise utility.
Matched route comparisons obtain a training signal from the same degraded
utterance and a fixed reference predictor. With the degraded text and label
held fixed, higher error after removal marks a contribution to preserve. When
removal lowers the error, the resulting reference prediction provides a
target for restraining harmful participation.
The signed difference determines where to apply each objective, while the
reference-route errors and predictions specify what the student should learn
on those samples.

We introduce RUMI, a training method that converts modality-removal
comparisons into sample-wise supervision for multimodal cooperation.
A fixed reference identifies beneficial visual contributions and harmful
audio participation on each degraded utterance. The resulting preservation
and restraint targets train the backbone's native fusion predictor, while
clean-path supervision maintains task fitting and reference predictions.
RUMI learns from these comparisons during training and handles degraded
inputs through the original single-pass inference graph.

Across controlled text degradation, RUMI improves Dynamic Affective
Consistency-Aware Fusion (DCAF)~\cite{lv2026dcaf} on CMU--MOSI and
CMU--MOSEI over the degradation-adapted reference, with its clearest gains
under severe masking. Under matched ASR training, RUMI outperforms both
no-utility and randomized-selection controls on all three transcript sources.
An MMIM implementation~\cite{han2021hierarchical} applies route-derived
supervision to a second backbone. MOSI route audits show lower harmful-audio
incidence and smaller oracle route-selection gaps.

The contributions are summarized as follows:
\begin{itemize}
    \item We identify the robustness--utility mismatch and introduce a matched
    modality-removal audit that reveals sample-wise utility beyond aggregate
    task performance.
    \item We propose RUMI, which converts signed route-error differences into
    preservation and restraint targets for multimodal cooperation while
    retaining the backbone's single-pass inference.
    \item We evaluate RUMI on two sentiment benchmarks and three ASR transcript
    sources, showing gains over degradation adaptation under severe masking
    and over matched controls under ASR noise.
\end{itemize}

\section{Method}

RUMI converts matched modality-removal errors into cooperation targets
(Fig.~\ref{fig:rumi-overview}). DCAF uses signed error differences to construct
preservation and restraint targets, while MMIM uses the lowest-error
reference-route prediction to supervise its fusion predictor.

\subsection{Matched Route-Error Profile}

Let $x=(T,A,V)$ be a clean utterance with sentiment label $y\in\mathbb{R}$,
and let $x'=(T',A,V)$ be its text-degraded counterpart. A fixed reference
predictor produces $\hat y_{\mathrm{full}}^t$ on $x'$ and
$\hat y_{-m}^t$ after removing auxiliary modality $m\in\{A,V\}$. These
predictions yield the matched profile
$\mathcal E_D^t(x')=\{e_{\mathrm{full}}^t,e_{-A}^t,e_{-V}^t\}$, where
$e(q)=|q-y|$ and $e_r^t=e(\hat y_r^t)$. Holding the degraded text and label
fixed makes the route errors directly comparable. We define the signed removal
utility
\begin{equation}
 U_m(x')=e_{-m}^{t}-e_{\mathrm{full}}^{t},
 \qquad m\in\{A,V\}.
 \label{eq:signed-utility}
\end{equation}
Thus, $U_m>0$ marks a modality whose removal increases reference error, whereas
$U_m<0$ marks one whose removal decreases it. Here, utility denotes the
label-conditioned change in reference task error under matched feature removal.

The DCAF instantiation selects two utility events:
\begin{equation}
 b_V=\mathbb{1}[U_V>\delta_t],
 \qquad
 b_A=\mathbb{1}[U_A<-\delta_t].
 \label{eq:utility-events}
\end{equation}
Here, $b_V$ marks samples on which vision improves the reference prediction,
and $b_A$ marks samples on which the No-A route is more reliable. The fixed
reference computes the route outputs and indicators, all detached before the
student update. Each indicator is evaluated per sample and activates only its
corresponding action.

All removal routes use feature-level zero intervention on the corresponding
modality tensor; the degraded text and paired utterance remain fixed.

\subsection{Utility-Conditioned Cooperation}

We train the student fusion predictor $g_\theta$ using utility-conditioned
targets. Its prediction $\hat y$ uses the training input, with auxiliary-modality
augmentation where specified in Sec.~3.1. On samples with $b_V=1$, the student is trained to outperform the
No-V reference by a margin, $e(\hat y)+\delta_V\le e_{-V}^{t}$. On samples
with $b_A=1$, it follows the more reliable No-A prediction,
$\hat y\approx\hat y_{-A}^{t}$. The two indicators are computed separately
and may both be active for one utterance.

DCAF implements these behaviors through its native fusion predictor. Let
$\operatorname{MMean}(z,b)$ denote the mean of $z$ over the samples selected by
$b$, returning zero for an empty selection. With $\operatorname{SL1}$ denoting
smooth-L1 loss, its training objective is
\begin{equation}
\begin{aligned}
 \mathcal J_{\mathrm{DCAF}}={}&\operatorname{SL1}(\hat y,y)
 +\mathcal R_{\mathrm{pres}}\\
 &+\lambda_V\operatorname{MMean}\!\left(
   \operatorname{SL1}(\hat y,y)
   +[\delta_V+e(\hat y)-e_{-V}^{t}]_+,b_V\right)\\
 &+\lambda_A\operatorname{MMean}\!\left(
   \operatorname{SL1}(\hat y,\hat y_{-A}^{t}),b_A\right).
\end{aligned}
\label{eq:dcaf-objective}
\end{equation}
The visual term combines task fitting with a reference-relative margin.
Its hinge penalty vanishes once the student outperforms No-V by
$\delta_V$, while task fitting remains active on the selected samples.
The audio term instead matches the No-A prediction. Samples selected by
neither event still receive task fitting and preservation regularization.
Each selected loss is normalized by its own active-sample count, giving the
visual and audio objectives separate averages.

The preservation regularizer combines
$\operatorname{SL1}(\hat y_c,y)$,
$\operatorname{SL1}(\hat y_c,\hat y_c^t)$, and
$\operatorname{SL1}(\hat y,\hat y_{\mathrm{full}}^t)$ with weights
$\lambda_c$, $\lambda_d$, and $\lambda_g$, respectively.
Here, $\hat y_c$ and $\hat y_c^t$ denote student and reference predictions
on the input before synthetic corruption, which is the clean input in the
controlled-corruption setting. The final term is the optional degraded
full-route anchor.
The clean task term fits sentiment labels, and clean prediction matching
retains the reference response on the same input. When enabled, the degraded
full-route anchor regularizes the student toward the reference under text
corruption.

\subsection{Backbone-Native Realization and Deployment}

For MMIM~\cite{han2021hierarchical}, the matched profile selects the lowest-error
reference route, whose prediction supervises the backbone's existing fusion
predictor. The reference evaluates the route set
$\mathcal R_M=\{\mathrm{full},-A,-V,-AV\}$ and sets
\begin{equation}
\begin{aligned}
 r^\star&=\arg\min_{r\in\mathcal R_M}e_r^t,\\
 y_\star^t&=\hat y_{r^\star}^t.
\end{aligned}
 \label{eq:mmim-route-target}
\end{equation}
MMIM updates its full-input fusion predictor using L1 task fitting on the
degraded and clean inputs, together with smooth-L1 matching to $y_\star^t$,
$\hat y_{\mathrm{full}}^t$, and $\hat y_c^t$; Sec.~3.1 gives the corresponding
weights. The modality encoders remain fixed.

Both instantiations start from their respective degradation-adapted models.
After training, the reference and removed-modality routes are discarded;
inference evaluates one full-input path with the updated fusion predictor.

\section{Experiments}

\subsection{Experimental Protocol}

We evaluate CMU--MOSI~\cite{zadeh2016mosi} and
CMU--MOSEI~\cite{zadeh2018mosei}, which are also used to evaluate recent
fusion architectures~\cite{hpfn2026}. MOSI uses unaligned features and
the official split. Random masking replaces selected tokens with
\texttt{[MASK]}, span masking masks contiguous spans, and token deletion
removes selected tokens; all three operators affect text alone.
MOSI uses rates $0$, $0.3$, $0.5$, and $0.7$; MOSEI uses dense
random-mask rates from $0.0$ to $0.9$.
Table~\ref{tab:stress} compares author-released native DCAF, a
validation-selected degradation-adapted reference, and RUMI, using identical
GELU fusion heads and evaluation inputs. RUMI checkpoints are selected on
validation data. Three RUMI training seeds crossed
with three corruption seeds yield nine paired evaluations per condition.
We average each utterance's paired gain over this grid, then bootstrap the
686 test utterances 10,000 times for 95\% CIs~\cite{efron1979bootstrap}.

MOSI uses $(\lambda_V,\lambda_A,\lambda_c,\lambda_d,\lambda_g)
=(.25,.25,.5,2,0)$ with $(\delta_V,\delta_t)=(.01,.02)$. We apply symmetric
auxiliary-modality dropout with probability $0.05+0.5r$, following modality-level
dropout regularization~\cite{neverova2016moddrop}. A five-epoch corruption curriculum is
used~\cite{bengio2009curriculum}. Reference utilities are computed before
auxiliary-modality dropout; the student's degraded task and utility losses use
the augmented input. MOSEI uses
$(.10,.25,.5,2,.5)$ with $(\delta_V,\delta_t)=(.02,.01)$; rates $0.3$, $0.5$,
and $0.7$ are sampled throughout without auxiliary-modality dropout. For MMIM,
$(\lambda_\star,\lambda_g,\lambda_c,\lambda_d)=(.05,2,1,2)$; task fitting
uses L1 and prediction matching uses smooth L1. Positive MAE gains denote lower
error for RUMI relative to the named control.

\subsection{Controlled Text Degradation}

RUMI's gains are most pronounced under severe masking. At rate $0.7$, MAE
decreases by $0.0157$ under random masking and $0.0144$ under span masking,
with paired 95\% CIs above zero. Table~\ref{tab:stress} reports the complete
corruption trajectories.

\begin{table}[t]
\centering
\caption{MOSI MAE with three RUMI training seeds crossed with three corruption
seeds. Gain is Adapted minus RUMI; $\dagger$ marks an utterance-bootstrap 95\%
CI above zero.}
\label{tab:stress}
\ninept
\setlength{\tabcolsep}{1.15pt}
\begin{tabular}{lcrrrl}
\toprule
Op. & Rate & Native & Adapt. & RUMI & Gain [95\% CI] \\
\midrule
Rand. & 0.0 & \textbf{.7133} & .7157 & .7183 & $-.0026\;[-.0087,.0035]$ \\
      & 0.3 & .9563 & \textbf{.9408} & .9410 & $-.0002\;[-.0076,.0071]$ \\
      & 0.5 & 1.1144 & 1.0814 & \textbf{1.0742} & $+.0072\;[-.0025,.0169]$ \\
      & 0.7 & 1.2750 & 1.2440 & \textbf{1.2283} & $+.0157^{\dagger}\;[.0034,.0281]$ \\
\midrule
Span  & 0.3 & .9568 & .9301 & \textbf{.9266} & $+.0035\;[-.0042,.0114]$ \\
      & 0.5 & 1.0855 & 1.0638 & \textbf{1.0523} & $+.0115^{\dagger}\;[.0017,.0214]$ \\
      & 0.7 & 1.2433 & 1.2208 & \textbf{1.2064} & $+.0144^{\dagger}\;[.0022,.0263]$ \\
\midrule
Drop  & 0.3 & .9614 & \textbf{.9568} & .9592 & $-.0024\;[-.0078,.0028]$ \\
      & 0.5 & 1.0919 & 1.0725 & \textbf{1.0706} & $+.0019\;[-.0040,.0078]$ \\
      & 0.7 & 1.2964 & 1.2882 & \textbf{1.2810} & $+.0072\;[-.0002,.0147]$ \\
\bottomrule
\end{tabular}
\end{table}

\begin{figure}[t]
\centering
\includegraphics[width=\columnwidth]{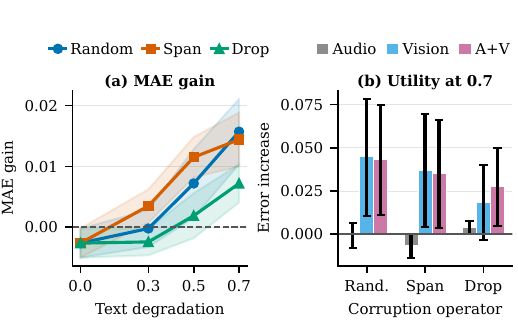}
\caption{MOSI robustness and utility. (a) Mean MAE gain across crossed training
and corruption seeds; shading denotes combined seed SD. (b) RUMI route utility
at rate $0.7$ over three seed-matched runs; positive values indicate higher error
after modality removal, and error bars show paired-sample bootstrap 95\% CIs.
$A+V$ denotes joint removal of both auxiliary modalities.}
\label{fig:stress-summary}
\end{figure}

Figure~\ref{fig:stress-summary} summarizes the full trajectories and utility.
The unnormalized gain AUCs are positive for random and span masking
($+0.0026$ and $+0.0042$) and near zero for token deletion ($+0.0001$).
At rate $0.7$, vision and joint auxiliary removal yield positive utility
estimates, while audio-only removal has a smaller effect
(Fig.~\ref{fig:stress-summary}b).

RUMI improves MOSEI MAE AUC over Adapted by $+.0012$
(95\% CI $[+.0003,+.0021]$). Its severe-region MAE gain is
$+.0038$ (95\% CI $[+.0023,+.0054]$) over rates $0.7$--$0.9$
(Table~\ref{tab:mosei}). At rate $0.9$, RUMI also improves correlation by $.0134$
and F1 by $.0145$
over Adapted (Table~\ref{tab:mosei}). The preservation-only control obtains
AUC $.5883$, compared with $.5887$ for full RUMI.

\begin{table}[t]
\centering
\caption{MOSEI robustness under random masking. MAE AUC is the unnormalized
trapezoidal integral over rates $0.0$--$0.9$; severe MAE averages rates
$0.7$, $0.8$, and $0.9$. Positive $\Delta$ denotes improvement over Adapted
according to each metric's direction.}
\label{tab:mosei}
\ninept
\setlength{\tabcolsep}{3.0pt}
\begin{tabular}{lrrrr}
\toprule
Metric & Native & Adapted & RUMI & $\Delta$ \\
\midrule
MAE AUC $\downarrow$ & .6059 & .5899 & \textbf{.5887} & $+.0012$ \\
Severe MAE $\downarrow$ & .7926 & .7665 & \textbf{.7626} & $+.0038$ \\
$r=.9$ MAE $\downarrow$ & .8222 & .7956 & \textbf{.7907} & $+.0049$ \\
$r=.9$ Corr $\uparrow$ & .3048 & .3249 & \textbf{.3383} & $+.0134$ \\
$r=.9$ Acc-2 $\uparrow$ & .5319 & .6435 & \textbf{.6622} & $+.0187$ \\
$r=.9$ F1 $\uparrow$ & .5470 & .6512 & \textbf{.6657} & $+.0145$ \\
\bottomrule
\end{tabular}
\end{table}

MOSEI results average three independently trained RUMI models with seeds
$1111$--$1113$.

\subsection{Utility Matching and Backbone Realization}

We first examine sample-wise utility matching under real ASR errors using
the MOSI--SpeechBrain, MOSI--IBM, and MOSI--iFlytek transcripts released with
SWRM~\cite{wu2022swrm} and subsequently studied under sentiment-word
substitution errors~\cite{sun2025connecting}.
For each seed, all three variants share the balanced three-source training
mixture, initialization, optimization, distillation, and modality dropout.
ASR transcripts are used directly without additional synthetic text
corruption; the preservation branch uses the same transcripts before
auxiliary-modality dropout. The matched control omits the utility-conditioned
targets.

The randomized control applies the same within-batch permutation to the
visual and audio utility indicators. The counts of all four indicator pairs
$(b_V,b_A)\in\{(0,0),(1,0),(0,1),(1,1)\}$ remain unchanged.
Each sample keeps its own label and reference predictions; the permutation
changes which samples receive the visual and audio objectives.

Under matched ASR training, RUMI reaches macro MAE $.8465$, compared with
$.8525$ for both the no-utility and randomized-selection controls
(Table~\ref{tab:asr}). Its paired gain over randomized
selection is $+.0060$ (95\% CI $[+.0031,+.0089]$).
RUMI outperforms both controls for every transcript source and training seed.
Matching the activation counts without the utility-to-sample pairing yields
essentially the same aggregate MAE as omitting the objectives. The gain over
randomized selection supports using the reference utility to assign
supervision to individual utterances. Native DCAF obtains macro MAE $.8342$ on the same
test sources.

\begin{table}[t]
\centering
\caption{MOSI MAE on three ASR transcript sources. Matched omits utility
supervision; Rand. permutes utility indicators within each training batch.
$\Delta_R$ is Rand. minus RUMI. Macro MAE averages sources. CIs bootstrap utterances after averaging
paired gains over training seeds (and sources for Macro).}
\label{tab:asr}
\ninept
\setlength{\tabcolsep}{1.5pt}
\begin{tabular}{@{}lrrrc@{}}
\toprule
Source & Matched & Rand. & RUMI & $\Delta_R$ [95\% CI] \\
\midrule
IBM & .8417 & .8420 & \textbf{.8349} & $+.0070\;[.0039,.0102]$ \\
iFlytek & .8177 & .8180 & \textbf{.8108} & $+.0072\;[.0040,.0104]$ \\
SpeechBrain & .8980 & .8977 & \textbf{.8939} & $+.0038\;[.0006,.0070]$ \\
\midrule
Macro & .8525 & .8525 & \textbf{.8465} & $+.0060\;[.0031,.0089]$ \\
\bottomrule
\end{tabular}
\end{table}

On MMIM, route-derived targets directly supervise the backbone's existing
fusion predictor. Across random-mask rates $0.3$, $0.5$, and $0.7$,
RUMI obtains mean MAE $1.0978$ (Native: $1.1028$; Adapted: $1.0964$),
evaluated using one validation-selected checkpoint and three corruption seeds.

\subsection{Route-Level Cooperation Analysis}

We analyze auxiliary-modality participation through full, no-audio,
no-vision, and text-only predictions. For predictor $f$, the oracle
route-selection gap is
\begin{equation}
    G_{\mathrm{oracle}}^f=e_{\{A,V\}}^f-
    \min\{e_{\{A,V\}}^f,e_{\{V\}}^f,e_{\{A\}}^f,e_{\varnothing}^f\}.
    \label{eq:oracle}
\end{equation}
Subscripts denote retained auxiliary modalities. Harmful-audio incidence is
$\Pr(e_{\{A,V\}}^f-e_{\{V\}}^f>\delta_t)$.
Harmful-audio incidence measures the proportion of samples for which
removing audio reduces error beyond $\delta_t$. The route-selection gap instead measures the error
difference from the best available route, including text-only prediction,
and retains the magnitude of that difference.
Relative to Adapted, RUMI lowers this incidence by $4.4$--$7.7$
percentage points and reduces the mean route-selection gap by
$.069$--$.079$ at rate $0.7$ (Table~\ref{tab:mechanism}).

\begin{table}[t]
\centering
\caption{MOSI route diagnostics at rate $0.7$ and validation ablations.
$\Delta_{\mathrm{asym}}$ denotes validation-MAE change relative to
RUMI with asymmetric auxiliary-modality dropout.}
\label{tab:mechanism}
\ninept
\setlength{\tabcolsep}{1.0pt}
\begin{tabular}{@{}lrrr@{}}
\toprule
\multicolumn{4}{l}{\textit{Route diagnostics at rate $0.7$}} \\
\cmidrule(lr){1-4}
\multicolumn{2}{l}{Operator} & \shortstack{Harmful-audio\\reduction} &
\shortstack{Route-gap\\reduction} \\
\midrule
\multicolumn{2}{l}{Random} & $4.4$ pp & $.0721$ \\
\multicolumn{2}{l}{Span} & $5.3$ pp & $.0692$ \\
\multicolumn{2}{l}{Drop} & $7.7$ pp & $.0793$ \\
\midrule
\multicolumn{4}{l}{\textit{Validation ablation}} \\
\cmidrule(lr){1-4}
Variant & MAE & Seed SD & $\Delta_{\mathrm{asym}}$ \\
\midrule
RUMI, symmetric (selected) & $\mathbf{.9617}$ & $.0032$ & $-.0030$ \\
RUMI, asymmetric (ref.) & $.9647$ & $.0037$ & $.0000$ \\
w/o audio target & $.9653$ & $.0036$ & $+.0006$ \\
w/o modality dropout & $.9660$ & $.0038$ & $+.0013$ \\
w/o visual target & $.9672$ & $.0037$ & $+.0025$ \\
w/o curriculum & $.9674$ & $.0040$ & $+.0027$ \\
w/o utility targets & $.9691$ & $.0035$ & $+.0044$ \\
\bottomrule
\end{tabular}
\end{table}

\subsection{Ablations and Deployment}

Within the asymmetric-dropout setting, removing both utility targets
increases validation MAE from $.9647$ to $.9691$, the largest change among
the reported removals. Symmetric auxiliary-modality dropout gives a
validation MAE of $.9617$ and is used for the main MOSI evaluation.
For the selected symmetric configuration at rate $.7$, paired MAE gains
over a matched no-utility control are $+.0044\,[-.0022,.0113]$,
$+.0046\,[-.0021,.0113]$, and $+.0003\,[-.0036,.0041]$ under random
masking, span masking, and deletion, respectively (95\% CIs).

DCAF contains $208.82$M parameters. RUMI updates the existing $6.50$M-parameter
fusion head. Deployment retains the original full-input graph without
additional parameters, routing decisions, or forward passes.

\section{Conclusion}
RUMI turns modality-removal comparisons into training supervision for
multimodal cooperation. Matched reference errors determine which samples
to supervise and provide preservation and restraint targets for the native
fusion predictor. On MOSI and MOSEI, RUMI improves degradation-adapted DCAF,
with the largest gains under severe masking. Under matched ASR training,
RUMI outperforms both no-utility and randomized-selection controls across
three transcript sources, supporting the value of sample-wise utility
matching. MOSI route audits show lower harmful-audio incidence and smaller
route-selection gaps. Learning from these comparisons during training
preserves single-pass inference, offering a practical way to incorporate
modality utility into multimodal model adaptation.

\smallskip
\noindent\textbf{Acknowledgments}\par
The authors used ChatGPT for language editing and coding assistance.
All edits and code were checked by the authors.

\clearpage
\bibliographystyle{IEEEbib}
\makeatletter
\let\rumi@thebibliography\thebibliography
\let\rumi@endthebibliography\endthebibliography
\renewenvironment{thebibliography}[1]{%
  \rumi@thebibliography{#1}\ninept
  \renewcommand{\baselinestretch}{.90}\selectfont
}{%
  \rumi@endthebibliography
}
\makeatother
\bibliography{references}

\begingroup
\ninept
\renewcommand{\baselinestretch}{.90}\selectfont
\noindent\textbf{Compliance with Ethical Standards}\par
This study uses the public CMU--MOSI and CMU--MOSEI datasets and
released ASR transcripts. It involves no new participant recruitment
or data collection.

\smallskip
\noindent\textbf{Funding and Conflicts of Interest}\par
The authors declare no financial
or nonfinancial conflicts of interest.
\endgroup

\end{document}